\documentclass[letterpaper,10pt,journal,twoside]{IEEEtran}

\usepackage{amsmath}   
\usepackage{amssymb}   
\usepackage{makecell}
\usepackage{xcolor}
\usepackage{xspace}
\usepackage{cite}
\usepackage[hidelinks]{hyperref}
\newcommand{\padone}[1]{\hphantom{0}#1}

\usepackage{siunitx}
\usepackage{etoolbox}

\robustify\bfseries
\makeatletter
\DeclareRobustCommand\onedot{\futurelet\@let@token\@onedot}
\def\@onedot{\ifx\@let@token.\else.\null\fi\xspace}
\def\eg{\emph{e.g}\onedot}

\makeatother

\newcommand{\rr}[1]{#1}

\usepackage{booktabs}
\usepackage{colortbl}
\usepackage{multirow}
\usepackage{tikz}
\usepackage{xcolor}
\usepackage{makecell}
\usepackage{graphicx}

\definecolor{boxblue}{HTML}{4A74C4}
\definecolor{boxorange}{HTML}{D57C3D}
\definecolor{boxgreen}{HTML}{73B66D}
\definecolor{boxred}{HTML}{C96061}
\definecolor{boxpurple}{HTML}{8C72B2}

\newcommand{\metricboxoffset}{0.17ex}

\makeatletter
\newcommand{\inlinecenter}[1]{%
  \raisebox{%
    \dimexpr
    (\ht\@arstrutbox-\dp\@arstrutbox-\height+\depth)/2
    +\metricboxoffset
    \relax
  }[0pt][0pt]{#1}%
}
\makeatother

\title{A2CFlow: Range-Aware Rectified Flow for Efficient Adverse-Weather LiDAR Restoration}

\author{Peiyang~Ni$^{1}$, Xiaorui~Sun$^{1}$, Lu~Zhang$^{2}$,~\IEEEmembership{Member,~IEEE,}
Heng~Tao~Shen$^{3}$,~\IEEEmembership{Fellow,~IEEE,}\\
Xiaofeng~Zhu$^{4}$,~\IEEEmembership{Fellow,~IEEE,} and
Ping~Hu$^{1}$,~\IEEEmembership{Senior Member,~IEEE}%
\thanks{Manuscript received: August 23, 2026; Revised: November 11, 2026; Accepted: December 6, 2026.}%
\thanks{This paper was recommended for publication by Editor Pascal Vasseur upon evaluation of the Associate Editor and Reviewers' comments.
This work was supported by the National Key Research and Development Program of China under Grant 2022YFA1004100 and by the National Natural Science Foundation of China under Grants 62476048 and 62572093.
\textit{(Corresponding author: Ping Hu.)}}%
\thanks{$^{1}$Peiyang Ni, Xiaorui Sun, and Ping Hu are with the School of Computer Science and Engineering, University of Electronic Science and Technology of China, Chengdu 611731, China (e-mail: chinahuping@gmail.com).}%
\thanks{$^{2}$Lu Zhang is with the School of Information and Communication Engineering, Dalian University of Technology, Dalian 116024, China.}%
\thanks{$^{3}$Heng Tao Shen is with the School of Computer Science and Technology, Tongji University, Shanghai 201804, China.}%
\thanks{$^{4}$Xiaofeng Zhu is with the School of Computer Science and Technology, Hainan University, Haikou 570228, China.}%
\thanks{\textcopyright~2026 IEEE. Personal use of this material is permitted. Permission from IEEE must be obtained for all other uses, in any current or future media, including reprinting/republishing this material for advertising or promotional purposes, creating new collective works, for resale or redistribution to servers or lists, or reuse of any copyrighted component of this work in other works.}%
\thanks{The code is available at \protect\url{https://github.com/bonjour-npy/A2CFlow}.}%
}

\hypersetup{
  pdftitle={A2CFlow: Range-Aware Rectified Flow for Efficient Adverse-Weather LiDAR Restoration},
  pdfauthor={Peiyang Ni, Xiaorui Sun, Lu Zhang, Heng Tao Shen, Xiaofeng Zhu, Ping Hu}
}

\begin{document}

\IEEEaftertitletext{\vspace{-17pt}}
\maketitle


\begin{abstract}
Adverse weather degrades LiDAR measurements nonuniformly, leaving distant regions and missing-return locations weakly constrained by the corrupted observation. Effective restoration must therefore suppress weather-induced clutter while reconstructing clean geometry that is poorly observed or absent. We introduce Adverse-to-Clear Flow (A2CFlow), a conditional rectified-flow framework that generates a clean range-and-reflectance scan from Gaussian noise conditioned on a single adverse-weather observation. To account for spatially varying restoration difficulty, we propose Range-Aware Flow Scheduling (RAFS), a physics-informed reparameterization derived from observed range and return validity. RAFS assigns location-dependent flow times, providing difficult regions with cleaner training states and greater early sampling progress without changing the transport endpoints or increasing network \rr{evaluations}. We further compress the transport into an efficient few-step distilled model that retains the benefits of range-aware scheduling. Extensive experiments demonstrate improved restoration fidelity and downstream perception on Adverse-KITTI, as well as zero-shot transfer to real adverse-weather scans, while retaining efficient inference.

\end{abstract}


\section{Introduction}

\IEEEPARstart{L}{\NoCaseChange{iDAR}} provides precise 3D geometry for autonomous driving and mobile robotics and has become a fundamental sensing modality for detection, mapping, planning, and navigation~\cite{KITTI}.
Its reliability, however, deteriorates markedly in fog, rain, and snow. 
Atmospheric particles attenuate laser energy, create spurious returns, and suppress valid measurements, producing point clouds that are simultaneously noisy and geometrically incomplete. 
More importantly, these effects are not uniform across a scan~\cite{ars-9-49-2011}. 
Nearby valid returns may still provide strong geometric evidence, whereas distant surfaces and missing-return locations can be only weakly constrained by the adverse-weather observation. 
Restoration must therefore solve two different problems at once: remove weather-induced corruption from observed measurements and reconstruct clean-scene geometry where reliable measurements are weak or entirely absent.

Most existing approaches are better suited to the first problem than the second. 
Adverse-weather LiDAR denoising methods identify and suppress corrupted measurements using spatial, temporal, frequency, or semantic cues~\cite{4DenoiseNet,TripleMixer}. 
Such discriminative formulations are effective when useful geometry is already present in the input, but they do not explicitly model the clean measurements lost through attenuation or occlusion. 
Multimodal approaches alleviate missing information by introducing cameras, radar, gated imaging, or other sensing modalities~\cite{palladin2024samfusion,he2026difffusion}, at the cost of additional hardware, calibration, synchronization, and system complexity. 
In parallel, generative LiDAR models have demonstrated strong priors for realistic scene geometry, including clear-weather synthesis~\cite{nakashima2024lidar,nakashima2025fast} and clear-to-adverse weather generation for data augmentation and robustness evaluation~\cite{fsrl,lisa,lss,weathergen,Ni_2026_CVPR}. 
\rr{R2DM also supports post-hoc completion through a known linear masking operator~\cite{nakashima2024lidar}, which treats observed returns as reliable. Adverse-weather restoration instead combines corrupted returns, nonlinear attenuation, and stochastic missing measurements. DPS~\cite{chung2023diffusion} enables more general likelihood guidance but requires a specified differentiable measurement model, which is not directly available for these compound weather effects.}

\rr{We therefore learn the adverse-to-clear inverse mapping through paired conditional generation. We introduce \emph{Adverse-to-Clear Flow} (A2CFlow), which uses physically simulated adverse--clean pairs to learn a conditional distribution of clean scans through rectified flow. The simulators supply aligned examples without requiring differentiable degradation operators or analytical likelihoods. Conditioning each network evaluation on the adverse scan anchors reconstruction to the observed scene, while the generative state supports recovery of missing measurements, jointly correcting corrupted returns and reconstructing absent geometry.}

Conditional generation alone, however, does not resolve an important property of this inverse problem: the strength of the conditioning evidence varies substantially across space. 
Conventional rectified flow evolves the entire sample with a single scalar flow time, implicitly assigning the same interpolation progress to every spatial location. 
This assumption is poorly matched to adverse-weather LiDAR. 
Under Beer--Lambert attenuation, the received signal decreases with propagation distance~\cite{Swinehart1962Beer}; moreover, because automotive LiDARs sample at approximately fixed angular resolution, the metric spacing between neighboring rays increases with range. 
Distant regions consequently contain fewer geometric anchors and are more susceptible to missing returns, while invalid locations may provide no direct depth evidence at all. 
Thus, locations that differ substantially in observation reliability are nevertheless presented to a conventional flow model at the same stage of the noise-to-clean transport.

This observation motivates \emph{Range-Aware Flow Scheduling} (RAFS), a physics-informed spatial reparameterization of conditional rectified flow. 
Instead of assigning one global flow time uniformly across the range image, RAFS derives location-dependent flow progress from two quantities available in the adverse observation: range and return validity. 
Locations supported by weaker geometric evidence are advanced further along the local noise-to-clean trajectory at the same global progress. 
During training, this exposes weakly constrained regions to cleaner intermediate states, providing stronger target evidence for conditional velocity regression. 
During sampling, RAFS allocates larger local-time increments to weakly constrained regions early in the trajectory, ensuring their macro-structures sufficiently materialize before subsequent refinement steps.

\rr{RAFS improves restoration without increasing network evaluations. Furthermore, since A2CFlow is built upon the deterministic ODE formulation of rectified flow, it can directly benefit from established trajectory compression techniques. Specifically, following the compression pipeline of R2Flow~\cite{nakashima2025fast}, we apply trajectory straightening (ReFlow)~\cite{FlowStraightAndFast} and timestep distillation~\cite{lee2024improving} to consolidate the learned RAFS transport into an efficient two-step solver, satisfying the latency constraints of real-time robotic perception while preserving the structural gains of range-aware scheduling.
To validate the proposed framework, we conduct extensive experiments on both synthetic and real adverse-weather LiDAR data. We train A2CFlow on paired adverse--clean scans from the simulated Adverse-KITTI benchmark and further evaluate its zero-shot transfer to real adverse-weather scans on SemanticSTF without fine-tuning. Our main contributions are summarized as follows:}

\begin{itemize}
    \item We formulate single-LiDAR adverse-weather restoration as conditional generative reconstruction and introduce A2CFlow, which uses rectified-flow transport to recover clean range and reflectance, including measurements missing from the corrupted observation.

    \item We propose RAFS, a physics-informed spatial reparameterization that derives location-dependent flow progress from observed range and return validity, \rr{providing weakly constrained regions with cleaner training states and redistributing trajectory sampling density to improve fine-grained structural recovery without increasing network evaluations.}
    \rr{\item By integrating established ReFlow and timestep distillation~\cite{nakashima2025fast}, we demonstrate that the restoration gains of RAFS effectively transfer to an efficient two-step solver and generalize zero-shot to real-world adverse-weather LiDAR perception.}
\end{itemize}

\section{Related Work}
\label{sec:related_work}

\noindent \textbf{Generative LiDAR modeling.}
Generative models have shown strong capability in learning realistic LiDAR distributions from range-view and 3D representations.
R2DM~\cite{nakashima2024lidar} applies DDPM~\cite{ddpm} to jointly generate range and reflectance images \rr{and further demonstrates LiDAR completion via mask-based replacement inference}, while R2Flow~\cite{nakashima2025fast} uses rectified flow to improve LiDAR generation fidelity and sampling efficiency.
A complementary line of work models adverse weather in the forward direction, transforming clear scans into foggy, rainy, or snowy observations for data augmentation and robustness evaluation~\cite{fsrl,lisa,lss,weathergen,Ni_2026_CVPR}.
These methods primarily address unconditional clean-scene synthesis or clear-to-adverse degradation. 
\rr{More generally, guidance-based methods such as DPS~\cite{chung2023diffusion} solve inverse problems at test time using a known differentiable forward operator.}
\rr{A2CFlow uses forward physical weather models~\cite{fsrl,lisa,lss} to obtain paired supervision and learns the conditional inverse distribution during training, jointly correcting corrupted returns and reconstructing missing measurements without a differentiable test-time degradation model.}

\noindent \textbf{Adverse-weather LiDAR restoration.}
Existing LiDAR restoration methods predominantly follow a discriminative denoising paradigm.
4DenoiseNet~\cite{4DenoiseNet} exploits temporal point-cloud sequences to identify transient weather-induced noise, while TripleMixer~\cite{TripleMixer} combines geometric, frequency, and channel cues to suppress adverse-weather artifacts.
Such methods are effective at identifying corrupted observations, but do not explicitly model clean measurements that are missing from the input.
Multimodal approaches instead compensate for degraded LiDAR using cameras, radar, gated imaging, or other auxiliary sensors~\cite{palladin2024samfusion,he2026difffusion}, introducing additional requirements for sensing hardware, calibration, and synchronization.
A2CFlow differs by using only a single LiDAR observation and treating missing measurements as a conditional reconstruction problem rather than solely as observed-point denoising.

\noindent \textbf{Spatially adaptive generative modeling.}
Recent diffusion models have relaxed the conventional assumption that all spatial dimensions share the same noise level or sampling schedule. MuLAN~\cite{sahoo2024diffusion} learns dimension-wise adaptive noise schedules, while Diffusion Forcing~\cite{chen2024diffusion} allows individual tokens to occupy different noise levels. PatchScaler~\cite{liu2024patchscaler} and Patch Forcing~\cite{Schusterbauer_2026_CVPR} further adapt sampling according to regional reconstruction or generation difficulty, assigning different amounts of computation or denoising progress across image patches. RAFS is related in spirit but targets a different source of heterogeneity: rather than learning generic visual difficulty, it derives location-dependent flow times from LiDAR sensing reliability encoded by range and return validity. The same spatial time map is used during training and sampling, redistributing transport progress within existing solver steps without altering the flow endpoints or increasing network evaluations.

\section{Methodology}
\label{sec:method}

\begin{figure*}[t]
  \centering
  \includegraphics[width=\textwidth]{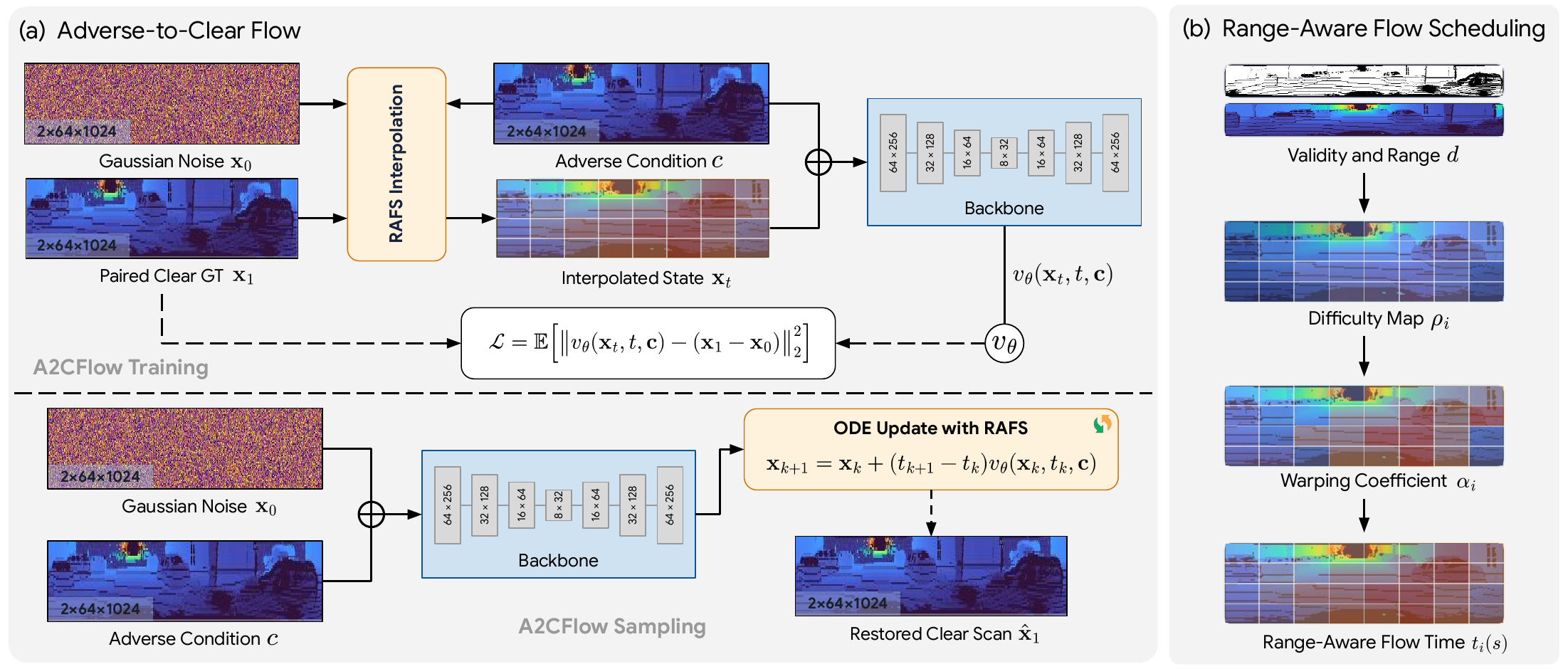}
  \caption{
  Overview of A2CFlow and Range-Aware Flow Scheduling (RAFS).
  A2CFlow learns a conditional transport from Gaussian noise to the paired clean LiDAR scan conditioned on an adverse-weather observation.
  RAFS reparameterizes the global flow progress into spatially varying local times according to observation reliability, allowing weakly constrained regions to progress earlier without additional network evaluations.
  }
  \label{fig:framework}
\end{figure*}

Figure~\ref{fig:framework} illustrates our framework.
A2CFlow formulates adverse-weather LiDAR restoration as conditional rectified-flow transport from Gaussian noise to an aligned clean scan, where the adverse scan conditions the transport to the observed scene context.
RAFS further replaces the conventional scalar flow time with a spatial time map derived from the adverse observation.
Finally, ReFlow and timestep distillation compress the learned transport for few-step inference.

\subsection{Conditional Rectified-Flow Restoration}
\label{subsec:pipeline}

Let $\mathbf{c}\in\mathbb{R}^{C\times H\times W}$ denote an adverse-weather LiDAR scan and $\mathbf{x}_1\in\mathbb{R}^{C\times H\times W}$ its aligned clean target, both represented as spherical range-view tensors:
\begin{equation}
  \mathbf{c}
  =
  [\mathbf{d}^{\mathrm{adv}},\mathbf{r}^{\mathrm{adv}}],
  \qquad
  \mathbf{x}_1
  =
  [\mathbf{d}^{\mathrm{clr}},\mathbf{r}^{\mathrm{clr}}].
  \label{eq:range_view_pair}
\end{equation}
Our goal is to model $p_{\mathrm{data}}(\mathbf{x}_1\mid\mathbf{c})$.
Given a Gaussian source
$\mathbf{x}_0\sim\mathcal{N}(\mathbf{0},\mathbf{I})$,
rectified flow defines the linear path:
\begin{equation}
  \mathbf{x}_t
  =
  (1-t)\mathbf{x}_0+t\mathbf{x}_1,
  \qquad
  \frac{d\mathbf{x}_t}{dt}
  =
  \mathbf{x}_1-\mathbf{x}_0,
  \quad t\in[0,1].
  \label{eq:rf_path}
\end{equation}
A2CFlow conditions the velocity field on the adverse scan at every network evaluation:
\begin{equation}
  v_\theta(\mathbf{x}_t,t,\mathbf{c})
  =
  F_\theta\!\left(
    [\mathbf{x}_t\,\|\,\mathbf{c}],t
  \right),
  \label{eq:conditional_velocity}
\end{equation}
where $[\cdot\,\|\,\cdot]$ denotes channel-wise concatenation and $F_\theta$ is implemented using a hierarchical diffusion transformer~\cite{nakashima2025fast}.
The model is trained with
\begin{equation}
  \mathcal{L}_{\mathrm{RF}}
  =
  \mathbb{E}\!\left[
    \left\|
      v_\theta(\mathbf{x}_t,t,\mathbf{c})
      -
      (\mathbf{x}_1-\mathbf{x}_0)
    \right\|_2^2
  \right],
  \qquad
  t\sim\mathcal{U}(0,1).
  \label{eq:rf_objective}
\end{equation}

At inference, the clean target is unavailable and the Gaussian source is transported according to
\begin{equation}
  \frac{d\mathbf{x}(t)}{dt}
  =
  v_\theta(\mathbf{x}(t),t,\mathbf{c}),
  \qquad
  \mathbf{x}(0)=\mathbf{x}_0.
  \label{eq:rf_ode}
\end{equation}
For a grid $\{t_k\}_{k=0}^{N}$, explicit Euler integration gives
\begin{equation}
  \mathbf{x}_{k+1}
  =
  \mathbf{x}_k
  +
  (t_{k+1}-t_k)
  v_\theta(\mathbf{x}_k,t_k,\mathbf{c}).
  \label{eq:rf_euler}
\end{equation}
\rr{A Gaussian source separates initialization from weather-induced corruption, while conditioning on $\mathbf{c}$ at every evaluation supplies scene constraints for reconstructing missing measurements.}
The predicted range-view endpoint is finally projected back to a 3D point cloud.

Conventional rectified flow assigns the same scalar $t$ to every spatial location.
This may be suboptimal for LiDAR restoration because the reliability of the adverse observation varies substantially across the scan.

\subsection{Range-Aware Flow Scheduling}
\label{subsec:rafs}

\noindent\textbf{Observation reliability.}
The adverse observation provides spatially nonuniform evidence about the underlying clean scene.
For a surface at range $d$, atmospheric transmission decreases approximately as $\exp(-2\beta d)$ under Beer--Lambert attenuation~\cite{Swinehart1962Beer}, where $\beta$ is the atmospheric extinction coefficient and the factor $2d$ accounts for the round-trip propagation of the LiDAR signal.
Consequently, distant surfaces tend to produce weaker returns.
Meanwhile, under approximately fixed angular sampling, the metric spacing between neighboring rays increases with range, so distant regions are also supported by sparser geometric observations.
Together, these effects make range a natural proxy for the reliability of valid returns.
Invalid locations are fundamentally more ambiguous because they contain no observed depth: a missing return may correspond either to genuinely empty space or to a surface whose return is suppressed by adverse weather.


We encode this spatial variation using a difficulty map computed solely from the adverse observation.
Let $d_i^{\mathrm{adv}}$ denote the observed range at location $i$, with validity indicator $m_i=\mathbb{I}\!\left(d_{\min}\le d_i^{\mathrm{adv}}\le d_{\max}\right)$, where $d_{\min}$ and $d_{\max}$ represent the minimum and maximum sensing range, respectively.
We define the local difficulty as follows: 
\begin{equation}
  \rho_i
  =
  \begin{cases}
    d_i^{\mathrm{adv}}/d_{\max},
    & m_i=1\\[4pt]
    p_i^{\mathrm{miss}}, & m_i=0
  \end{cases},
  \qquad
  \rho_i\in[0,1].
  \label{eq:rafs_range_map}
\end{equation}
Here, $p_i^{\mathrm{miss}}$ is the probability that an invalid adverse-weather pixel corresponds to a valid clean-weather return, predicted by a lightweight logistic regressor \rr{fitted offline on the training split and frozen, using a scan-row prior, horizontal gap span, and frame validity ratio}.
Thus, the difficulty of valid returns increases with range, while invalid locations are assigned a soft estimate of their missing-return likelihood.

\noindent\textbf{Spatial flow-time reparameterization.}
Let $s\in[0,1]$ denote a global virtual time.
\rr{RAFS uses a physically motivated power-law heuristic to assign location-dependent flow times:}
\begin{equation}
  \alpha_i
  =
  \frac{1}{1+\gamma\rho_i},
  \qquad
  t_i(s)
  =
  s^{\alpha_i},
  \qquad
  \gamma\geq0.
  \label{eq:rafs_time_warp}
\end{equation}
Because $\alpha_i\leq1$, we have $t_i(s)\geq s$ for $s\in(0,1)$.
\rr{The dependence on local difficulty satisfies}
\begin{equation}
  \frac{\partial t_i(s)}{\partial\rho_i}
  =
  -\frac{\gamma s^{\alpha_i}\log s}
  {(1+\gamma\rho_i)^2}
  \geq0,
  \label{eq:rafs_monotonicity}
\end{equation}
so less reliable locations receive greater local flow progress when $\gamma>0$.
\rr{When $\gamma=0$, $t_i(s)=s$ everywhere, and RAFS reduces exactly to uniform A2CFlow.
The warp also preserves $t_i(0)=0$ and $t_i(1)=1$ for all $i$, retaining the original Gaussian and clean endpoints.}

\rr{During training, the resulting higher-SNR intermediate states supply stronger target-side structural evidence where the adverse observation is weak or missing, improving velocity learning for reconstructing poorly observed geometry.
During sampling, reliable observed returns provide persistent geometric context, while denser local-time sampling near the clean endpoint supports fine-grained structural refinement.}

Let $\mathbf{t}(s)=\{t_i(s)\}_{i=1}^{HW}$.
The corresponding interpolation is
\begin{equation}
  \widetilde{\mathbf{x}}_s^{(i)}
  =
  (1-t_i(s))\mathbf{x}_0^{(i)}
  +
  t_i(s)\mathbf{x}_1^{(i)},
  \label{eq:rafs_path}
\end{equation}
with local-time velocity
\begin{equation}
  \frac{\partial
  \widetilde{\mathbf{x}}_s^{(i)}}{\partial t_i}
  =
  \mathbf{x}_1^{(i)}-\mathbf{x}_0^{(i)}.
\end{equation}
The same $t_i$ is applied to range and reflectance at each spatial location.
Training minimizes
\begin{equation}
  \mathcal{L}_{\mathrm{RAFS}}
  =
  \mathbb{E}\!\left[
    \frac{1}{HW}
    \sum_{i=1}^{HW}
    \left\|
      v_\theta^{(i)}
      \!\left(
        \widetilde{\mathbf{x}}_s,
        \mathbf{t}(s),
        \mathbf{c}
      \right)
      -
      (\mathbf{x}_1^{(i)}-\mathbf{x}_0^{(i)})
    \right\|_2^2
  \right].
  \label{eq:rafs_objective}
\end{equation}
The regression target remains the velocity with respect to local time $t_i$; the deterministic conversion between $t_i$ and $s$ is applied only during sampling.
\rr{Local times are averaged within patches before embedding. The embeddings are average-pooled across encoder scales and reused at corresponding decoder scales for adaptive normalization.}


\noindent\textbf{Range-aware sampling.}
Because the network predicts velocity with respect to local time,
\begin{equation}
  \frac{d\mathbf{x}^{(i)}(s)}{ds}
  =
  v_\theta^{(i)}
  \!\left(
    \mathbf{x}(s),\mathbf{t}(s),\mathbf{c}
  \right)
  \frac{dt_i(s)}{ds}.
  \label{eq:rafs_chain_rule}
\end{equation}
For a global grid $0=s_0<\cdots<s_N=1$, we integrate the known time-warp factor exactly:
\begin{equation}
  \Delta t_i^{(k)}
  =
  \int_{s_k}^{s_{k+1}}
  \frac{dt_i(s)}{ds}\,ds
  =
  s_{k+1}^{\alpha_i}
  -
  s_k^{\alpha_i}.
  \label{eq:rafs_time_increment}
\end{equation}
The sampling update becomes
\begin{equation}
  \mathbf{x}_{k+1}^{(i)}
  =
  \mathbf{x}_k^{(i)}
  +
  \Delta t_i^{(k)}
  v_\theta^{(i)}
  \!\left(
    \mathbf{x}_k,\mathbf{t}(s_k),\mathbf{c}
  \right).
  \label{eq:rafs_sampling_update}
\end{equation}
For $\alpha_i<1$, $t_i(s)$ is concave, which front-loads local-time progress toward the early sampling stages. Moreover, more difficult locations have smaller $\alpha_i$ and thus advance more rapidly at the beginning of the trajectory.
Because all locations are updated within the same network evaluation, RAFS does not increase NFE.
Setting $\gamma=0$ recovers the uniform Euler sampler in Equation~\eqref{eq:rf_euler}.

\subsection{Few-Step Compression}
\label{subsec:few_step}

RAFS introduces no additional network evaluations, but accurate integration of the aforementioned rectified-flow model can still require many solver steps.
We therefore apply ReFlow and timestep distillation~\cite{FlowStraightAndFast,lee2024improving,nakashima2025fast} to obtain efficient few-step models.

The original rectified-flow objective pairs each clean endpoint with an independently sampled Gaussian source.
This random coupling can induce curved transport trajectories that are poorly approximated by coarse numerical integration.
ReFlow instead constructs a coupling from the trained teacher.
Given a teacher $\Phi_{\mathrm{T}}$ \rr{trained under RAFS with spatial local times $t_i(s)$ (Eqs.~\eqref{eq:rafs_path}--\eqref{eq:rafs_objective}), we first integrate along the spatially scheduled trajectory using Eqs.~\eqref{eq:rafs_time_increment}--\eqref{eq:rafs_sampling_update} to generate the restored endpoint:}
\begin{equation}
  \widehat{\mathbf{x}}_1^{\mathrm{T}}
  =
  \Phi_{\mathrm{T}}(\mathbf{x}_0;\mathbf{c}),
\end{equation}
and train a second rectified-flow model along
\begin{equation}
  \mathbf{x}_{\tau}^{\mathrm{R}}
  =
  (1-\tau)\mathbf{x}_0
  +
  \tau\widehat{\mathbf{x}}_1^{\mathrm{T}}.
  \label{eq:reflow_interpolant}
\end{equation}
\rr{ReFlow learns a scalar-time transport from the RAFS teacher's source--endpoint couplings, transferring its restored geometry without retaining the teacher's spatial time parameterization. Following R2Flow~\cite{nakashima2025fast}, we use U-shaped time sampling and a pseudo-Huber loss.}

\rr{Using new endpoints $\widehat{\mathbf{x}}_1^{\mathrm{R}}$ generated by ReFlow, timestep distillation regresses $\widehat{\mathbf{x}}_1^{\mathrm{R}}-\mathbf{x}_0$ on the corresponding linear interpolants at $\tau\in\{0,1/2\}$ with the same pseudo-Huber loss. The final student $v_\psi$ performs two Euler updates:}
\begin{equation}
\rr{
\begin{aligned}
\widehat{\mathbf{x}}_{1/2}
&=
\mathbf{x}_0+\tfrac12 v_\psi(\mathbf{x}_0,0,\mathbf{c}),\\
\widehat{\mathbf{x}}_1
&=
\widehat{\mathbf{x}}_{1/2}
+\tfrac12 v_\psi(\widehat{\mathbf{x}}_{1/2},1/2,\mathbf{c}).
\end{aligned}
}
\end{equation}


\section{Experiments}
\label{sec:exp}

\subsection{Experimental Setup}
\label{subsec:experimental_setup}

\begin{table*}[ht]
  \centering
  \caption{Restoration fidelity on Adverse-KITTI. NFE denotes the number of network function evaluations. JSD and MMD are multiplied by $10^2$ and $10^4$, respectively. Best results are shown in \textbf{bold}, and second-best results are underlined.}
  \label{tab:fidelity}

  \begingroup
  \small
  \renewcommand{\arraystretch}{1.12}
  \setlength{\tabcolsep}{4.5pt}
  \sisetup{
    text-series-to-math = true,
    table-model-setup   = \bfseries
  }

  \begin{tabular*}{\textwidth}{
      @{\extracolsep{\fill}}
      l
      S[table-format=3.0]
      S[table-format=3.2]
      S[table-format=2.2]
      S[table-format=2.2]
      S[table-format=2.2]
      S[table-format=2.2]
      S[table-format=1.2]
      S[table-format=1.2]
      S[table-format=1.2]
      @{}
    }
    \toprule

    \multirow{2}{*}{\raisebox{-1ex}{\makecell[c]{Method}}}
    & \multicolumn{1}{c}{\multirow{2}{*}{\raisebox{-1ex}{\makecell[c]{NFE}}}}
    & \multicolumn{2}{c}{Range View}
    & \multicolumn{4}{c}{3D Geometry}
    & \multicolumn{2}{c}{BEV} \\
    \cmidrule(lr){3-4}
    \cmidrule(lr){5-8}
    \cmidrule(lr){9-10}

    &
    & \multicolumn{1}{c}{FRD $\downarrow$}
    & \multicolumn{1}{c}{FRID $\downarrow$}
    & \multicolumn{1}{c}{FPD $\downarrow$}
    & \multicolumn{1}{c}{FSVD $\downarrow$}
    & \multicolumn{1}{c}{FPVD $\downarrow$}
    & \multicolumn{1}{c}{CD $\downarrow$}
    & \multicolumn{1}{c}{JSD $\downarrow$}
    & \multicolumn{1}{c}{MMD $\downarrow$} \\
    \midrule

    4DenoiseNet~\cite{4DenoiseNet}
    & 1 & 280.55 & 13.67 & 36.02 & 21.84 & 19.90 & 0.58 & 8.13 & 2.99 \\

    TripleMixer~\cite{TripleMixer}
    & 1 & 279.05 & 13.75 & 35.94 & 21.85 & 19.93 & 0.57 & 8.13 & 2.96 \\

    R2DM~\cite{nakashima2024lidar}
    & 256 & 159.42 & 6.55 & 24.40 & 22.73 & 24.23 & 0.80 & 5.33 & 5.41 \\

    R2Flow~\cite{nakashima2025fast}
    & 2 & 61.01 & 2.43 & 8.33 & 20.32 & 21.68 & 0.13 & \underline{0.89} & \bfseries 0.03 \\

    \rr{Direct Regression}
    & 1
    & 95.65
    & 7.36
    & 34.08
    & 42.90
    & 41.32
    & 0.16
    & 1.16
    & \underline{0.05} \\

    \midrule

    \textbf{A2CFlow-Teacher}
    & 256
    & \bfseries 54.67
    & \bfseries 1.52
    & \bfseries 5.26
    & \bfseries 4.59
    & \bfseries 6.28
    & \bfseries 0.10
    & \bfseries 0.84
    & \bfseries 0.03 \\

    \textbf{A2CFlow}
    & 2
    & \padone{\underline{56.67}}
    & \padone{\underline{1.88}}
    & \underline{6.86}
    & \underline{13.08}
    & \underline{14.94}
    & \underline{0.11}
    & \bfseries 0.84
    & \bfseries 0.03 \\

    \bottomrule
  \end{tabular*}

  \endgroup
\end{table*}

\noindent\textbf{Datasets.}
We construct \emph{Adverse-KITTI} from the Weather-KITTI data released with TripleMixer~\cite{TripleMixer}.
Weather-KITTI applies FSRL, LISA, and LSS~\cite{fsrl,lisa,lss} to SemanticKITTI scans~\cite{behley2019iccv} to synthesize fog, rain, and snow.
We further pair each adverse scan with its original clean frame, enabling both distribution-level and frame-wise restoration evaluation.
Sequences 00, 05, 10, and 15 are used for testing, and the remaining sequences for training and validation.
The same sequence split is used across all weather conditions and methods, yielding 33,034 training pairs and 10,403 test pairs per weather condition.
We further evaluate zero-shot transfer on SemanticSTF~\cite{xiao20233d}, the densely annotated extension of Seeing Through Fog~\cite{bijelic2020seeing}, which contains real scans under dense fog, light fog, rain, and snow.
All restoration models are trained only on Adverse-KITTI and evaluated on SemanticSTF without fine-tuning or test-time adaptation.

\noindent\textbf{Metrics.}
For restoration fidelity on Adverse-KITTI, we follow the LiDAR evaluation protocol of R2Flow~\cite{nakashima2025fast}.
We report Fr\'echet distances computed on \rr{range-and-reflectance image (FRD), range-only image (FRID)}, point-cloud (FPD), sparse-volume (FSVD), and point-volume (FPVD) representations, together with Jensen--Shannon divergence (JSD) and maximum mean discrepancy (MMD) in bird's-eye view.
Because paired clean targets are available, we additionally report Chamfer distance (CD) to measure frame-wise geometric accuracy.
Lower values indicate better performance for all restoration metrics.
We evaluate downstream perception using SpUNet as implemented in Pointcept~\cite{pointcept}.
The segmentation model is trained exclusively on clean SemanticKITTI and kept frozen throughout evaluation.
We report mean intersection over union (mIoU), mean class accuracy (mAcc), and per-class IoU.
Using the same frozen clean-domain segmenter on both Adverse-KITTI and SemanticSTF allows us to evaluate whether restored geometry remains useful for perception without task-specific adaptation.

\noindent\textbf{Baselines and implementation.}
We compare with the discriminative restoration methods 4DenoiseNet \rr{(4DN)}~\cite{4DenoiseNet} and TripleMixer \rr{(TM)}~\cite{TripleMixer}, as well as the generative LiDAR models R2DM~\cite{nakashima2024lidar} and R2Flow~\cite{nakashima2025fast}.
Since R2DM and R2Flow were originally developed for unconditional generation, we adapt them to paired adverse-to-clear restoration by conditioning on the adverse scan.
Conditional R2Flow uses the same global flow time at all spatial locations and the same two-evaluation acceleration pipeline, making it the closest matched baseline for isolating the effect of RAFS.
\rr{We include a matched \emph{Direct Regression} baseline that predicts the clean scan from $\mathbf{c}$ in one evaluation, using the same HDiT backbone, training split, and training schedule.}
Each scan is represented as a $64\times1024$ spherical range image containing log-scaled depth and reflectance.
A2CFlow uses an HDiT backbone~\cite{crowson2024hdit,nakashima2025fast} with 128 base channels.
The 1-RF teacher is trained for 320k iterations using AdamW, a global batch size of 8, and a learning rate of $10^{-4}$.
\rr{Unless otherwise stated, we use $\gamma=0.2$.}
ReFlow and timestep distillation are applied to both uniform and RAFS models to obtain their corresponding few-step students.
External baselines are retrained on the same data split following their original settings whenever applicable.
All experiments are conducted on NVIDIA RTX PRO 6000 Blackwell GPUs.

\subsection{Restoration Fidelity}
\label{subsec:restoration_fidelity}

\noindent\textbf{Quantitative comparison.}
Table~\ref{tab:fidelity} reports restoration fidelity on Adverse-KITTI.
\rr{With the same HDiT backbone, conditional R2Flow reduces FPD from $34.08$ to $8.33$ and FSVD from $42.90$ to $20.32$ relative to Direct Regression, while lowering CD from $0.16$ to $0.13$.
These joint gains in 3D structural fidelity and paired geometric accuracy establish the benefit of conditional flow transport beyond backbone capacity.}

The matched two-NFE comparison between R2Flow and A2CFlow isolates the benefit of range-aware scheduling.
With the same inference budget, A2CFlow reduces FRD from $61.01$ to $56.67$, FPD from $8.33$ to $6.86$, FSVD from $20.32$ to $13.08$, FPVD from $21.68$ to $14.94$, and CD from $0.13$ to $0.11$, while also improving FRID and JSD and matching the best MMD.
The larger gains on point- and volume-based metrics suggest that RAFS primarily improves 3D structural fidelity rather than only range-view statistics.
A2CFlow-Teacher achieves the best or tied-best result on all reported metrics.
\rr{Compressing it into two evaluations preserves strong range-view and point-level accuracy (e.g., FRD increases from $54.67$ to $56.67$ and CD from $0.10$ to $0.11$), though volume-based metrics (FSVD and FPVD) exhibit a larger degradation under the $128\times$ step reduction.
The two-step model ranks second on the six range-view and 3D metrics and ties for best on both BEV metrics, offering a favorable fidelity--efficiency trade-off.}

\begin{figure}[t]
  \centering
  \includegraphics[width=\columnwidth]{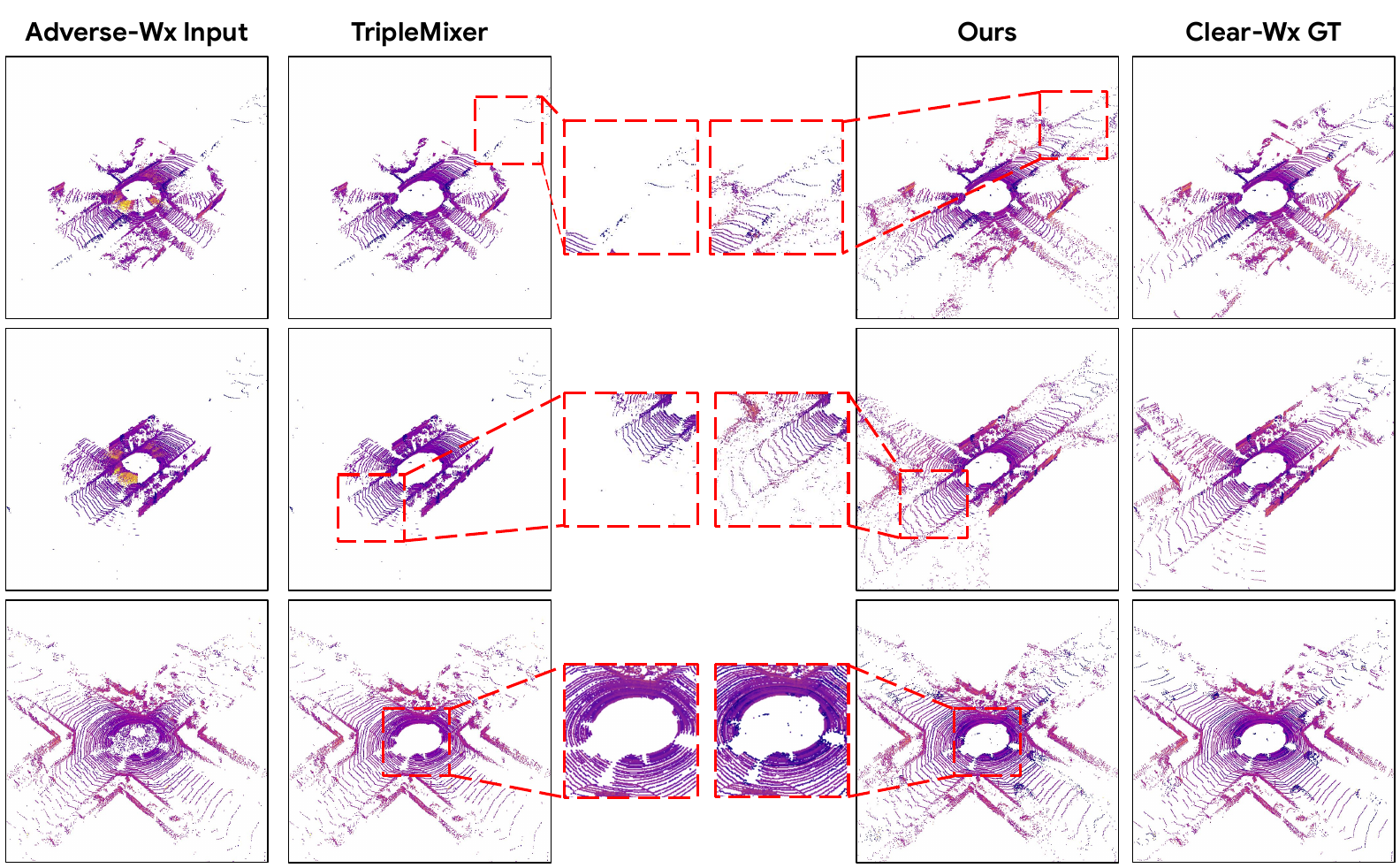}
  \caption{
  Qualitative comparison on Adverse-KITTI.
  TripleMixer removes many weather-induced returns but cannot recover geometry missing from the input.
  Our method reconstructs denser and more complete scene structure that more closely matches the paired clean target.
  Red boxes highlight representative regions.
  }
  \label{fig:qualitative_comparison}
\end{figure}

\sisetup{
  number-mode = text,
  reset-text-family = false,
  reset-text-series = false,
  reset-text-shape = false,
  table-number-alignment = center
}

\newcommand{\sshead}[1]{%
  \multicolumn{1}{c}{%
    \rotatebox[origin=c]{45}{\scriptsize #1}%
  }%
}

\newcommand{\ssheadsep}[1]{%
  \multicolumn{1}{c|}{%
    \rotatebox[origin=c]{45}{\scriptsize #1}%
  }%
}

\begin{table*}[ht]
  \centering
  \caption{Quantitative evaluation (\%) of restoration quality via downstream semantic segmentation on Adverse-KITTI.}
  \label{tab:ss}

  \vspace{-0.1cm}
  \begingroup

  \sisetup{
    text-series-to-math = true,
    table-model-setup   = \bfseries
  }

  \renewcommand{\arraystretch}{1.4}
  \setlength{\tabcolsep}{2.0pt}

  \resizebox{\textwidth}{!}{%
    \begin{tabular}{
        l|
        *{7}{S[table-format=2.2]}
        S[table-format=1.2]
        *{11}{S[table-format=2.2]}
        |
        *{2}{S[table-format=2.2]}
      }
      \toprule

      Method
      & \sshead{car}
      & \sshead{bi.cle}
      & \sshead{mt.cle}
      & \sshead{truck}
      & \sshead{oth-v.}
      & \sshead{pers.}
      & \sshead{bi.list}
      & \sshead{mt.list}
      & \sshead{road}
      & \sshead{parki.}
      & \sshead{sidew.}
      & \sshead{oth-g.}
      & \sshead{build.}
      & \sshead{fence}
      & \sshead{veget.}
      & \sshead{trunk}
      & \sshead{terra.}
      & \sshead{pole.}
      & \ssheadsep{traf.}
      & \sshead{mIoU}
      & \sshead{mAcc} \\
      \hline

      \textit{Adverse Input}
      & 55.89
      & 51.72
      & 46.03
      & 62.64
      & 45.21
      & 58.13
      & 56.55
      & 0.00
      & 86.85
      & 81.67
      & 84.67
      & 44.74
      & 77.37
      & 72.31
      & 58.79
      & 58.55
      & 68.10
      & 47.19
      & 4.18
      & 55.82
      & 65.55 \\

      \textit{Clear Input}
      & 97.55
      & 55.39
      & 78.89
      & 88.90
      & 80.04
      & 79.83
      & 91.90
      & 0.03
      & 94.78
      & 63.26
      & 83.59
      & 0.87
      & 92.08
      & 66.92
      & 88.44
      & 71.41
      & 75.52
      & 64.09
      & 51.97
      & 69.76
      & 77.32 \\

      \hline

      4DN~\cite{4DenoiseNet}
      & 56.08
      & 52.19
      & 50.01
      & 65.62
      & 50.36
      & 61.06
      & 60.60
      & 0.00
      & 86.88
      & 81.78
      & 84.74
      & 46.58
      & 77.44
      & 72.69
      & 74.76
      & 59.24
      & 68.91
      & 48.97
      & 34.09
      & 59.58
      & 66.38 \\

      TM~\cite{TripleMixer}
      & 56.23
      & \bfseries 52.20
      & 50.97
      & 65.26
      & 51.44
      & 60.81
      & 59.89
      & 0.00
      & 86.86
      & 81.88
      & 84.76
      & 46.13
      & 77.45
      & 72.87
      & 74.78
      & 59.22
      & 69.02
      & 49.46
      & 33.93
      & 59.64
      & 66.42 \\

      R2DM~\cite{nakashima2024lidar}
      & 45.37
      & 23.87
      & 33.97
      & 46.56
      & 40.70
      & 40.15
      & 37.11
      & 0.47
      & 54.95
      & 52.78
      & 53.70
      & 20.74
      & 35.04
      & 48.67
      & 37.91
      & 35.14
      & 26.67
      & 30.97
      & 16.73
      & 35.87
      & 49.24 \\

      R2Flow~\cite{nakashima2025fast}
      & 71.41
      & 44.38
      & 59.03
      & 72.92
      & 68.23
      & 63.65
      & 64.95
      & 1.88
      & 86.93
      & 77.67
      & 81.71
      & 47.90
      & 71.03
      & 71.98
      & 69.79
      & 61.03
      & 64.90
      & 51.85
      & 41.44
      & 61.72
      & 71.36 \\

      \hline
      \textbf{A2CFlow}
      & \bfseries 76.25
      & 51.09
      & \bfseries 65.76
      & \bfseries 79.78
      & \bfseries 72.81
      & \bfseries 67.76
      & \bfseries 68.72
      & \bfseries 2.26
      & \bfseries 94.58
      & \bfseries 85.94
      & \bfseries 89.71
      & \bfseries 53.78
      & \bfseries 83.34
      & \bfseries 78.64
      & \bfseries 75.79
      & \bfseries 66.37
      & \bfseries 76.06
      & \bfseries 55.82
      & \bfseries 45.11
      & \bfseries 67.87
      & \bfseries 76.95 \\

      \bottomrule
    \end{tabular}%
  }

  \vspace{-0.2cm}
  \endgroup
\end{table*}

\noindent\textbf{Qualitative comparison.}
Figure~\ref{fig:qualitative_comparison} further illustrates the difference between discriminative filtering and generative restoration.
TripleMixer effectively removes a large fraction of weather-induced clutter, but its output remains sparse in regions where valid returns have been attenuated or removed, since filtering cannot recover geometry that is absent from the observation.
In contrast, our method reconstructs missing scene structure rather than only suppressing corrupted measurements, producing denser and more spatially coherent surfaces that better agree with the paired clean reference.
The enlarged regions show that these improvements are not limited to nearby objects: far-range structures, where the adverse observation provides weaker geometric evidence, are also recovered more completely.
This qualitative behavior is consistent with the quantitative gains in point- and volume-based metrics, which indicate improved 3D structural fidelity rather than merely cleaner range-view measurements.

\subsection{Downstream Perception and Real-World Transfer}
\label{subsec:downstream_perception}

\begin{table}[t]
  \centering
  \caption{Zero-shot semantic segmentation performance (\%) on SemanticSTF using a SemanticKITTI-trained segmenter.}
  \label{tab:ss_real}
  \begingroup
  \small
  \renewcommand{\arraystretch}{1.18}

  \sisetup{
    number-mode = text,
    reset-text-family = false,
    reset-text-series = false,
    reset-text-shape = false,
    table-number-alignment = center,
    text-series-to-math = true,
    table-model-setup = \bfseries
  }

  \begin{tabular*}{0.48\textwidth}{
      @{\extracolsep{\fill}}
      l|
      S[table-format=2.2]
      S[table-format=2.2]
      S[table-format=2.2]
      S[table-format=2.2]|
      S[table-format=2.2]
      S[table-format=2.2]
      @{}
    }
    \toprule

    Method
    & {D-Fog}
    & {L-Fog}
    & {Rain}
    & {Snow}
    & {mIoU}
    & {mAcc} \\
    \hline

    \textit{Raw Input}
    & 18.75
    & 12.79
    & 7.41
    & 5.08
    & 11.29
    & 24.02 \\

    \hline

    4DN~\cite{4DenoiseNet}
    & 22.13
    & 14.99
    & 8.35
    & 6.06
    & 13.30
    & 28.28 \\

    TM~\cite{TripleMixer}
    & 21.70
    & 14.66
    & 8.65
    & 5.96
    & 13.06
    & 27.67 \\

    R2DM~\cite{nakashima2024lidar}
    & 22.42
    & 25.11
    & 22.05
    & 14.74
    & 21.60
    & 30.83 \\

    R2Flow~\cite{nakashima2025fast}
    & 23.78
    & 29.34
    & 25.22
    & 22.57
    & 26.52
    & 35.82 \\

    \hline
    \textbf{A2CFlow}
    & \bfseries 24.23
    & \bfseries 30.63
    & \bfseries 26.43
    & \bfseries 24.70
    & \bfseries 27.94
    & \bfseries 37.51 \\

    \bottomrule
  \end{tabular*}

  \vspace{-0.2cm}
  \endgroup
\end{table}

\rr{Evaluating restoration in the real world is challenging because aligned clear-weather ground truth is physically unavailable in dynamic outdoor scenes.
We evaluate how restoration supports downstream perception on Adverse-KITTI and whether these benefits extend beyond simulated training degradations to real SemanticSTF scans.
Both evaluations use the same SpUNet trained exclusively on clean SemanticKITTI and kept frozen, with each restoration method serving as a preprocessing frontend without task-specific adaptation.
}

\vspace{1ex}
\noindent\textbf{Perception on Adverse-KITTI.}
Table~\ref{tab:ss} reports semantic segmentation performance on the paired Adverse-KITTI benchmark.
The adverse input itself achieves $55.82$ mIoU and $65.55$ mAcc.
Discriminative restoration provides only modest improvements, with TripleMixer reaching $59.64$ mIoU and $66.42$ mAcc.
Conditional R2Flow substantially improves performance to $61.72$ mIoU and $71.36$ mAcc, showing that generative recovery of missing measurements is beneficial for downstream scene understanding.
Our two-step RAFS model further increases performance to $67.87$ mIoU and $76.95$ mAcc, outperforming conditional R2Flow by $6.15$ and $5.59$ percentage points, respectively.
The improvement is broad across semantic categories: our method obtains the best IoU on 18 of the 19 classes.
Compared with R2Flow, particularly large gains are observed for building, terrain, sidewalk, parking, and road, indicating improved recovery of extended surfaces and their spatial boundaries.
These results are important because the downstream network is never adapted to restored data; the improvement must therefore arise from changes in the restored geometry presented to the fixed clean-trained segmenter.
Together with the fidelity results in Table~\ref{tab:fidelity}, this suggests that RAFS improves not only distribution-level similarity but also the spatial organization of reconstructed scene structure.

\begin{figure}[t]
  \centering
  \includegraphics[width=\columnwidth]{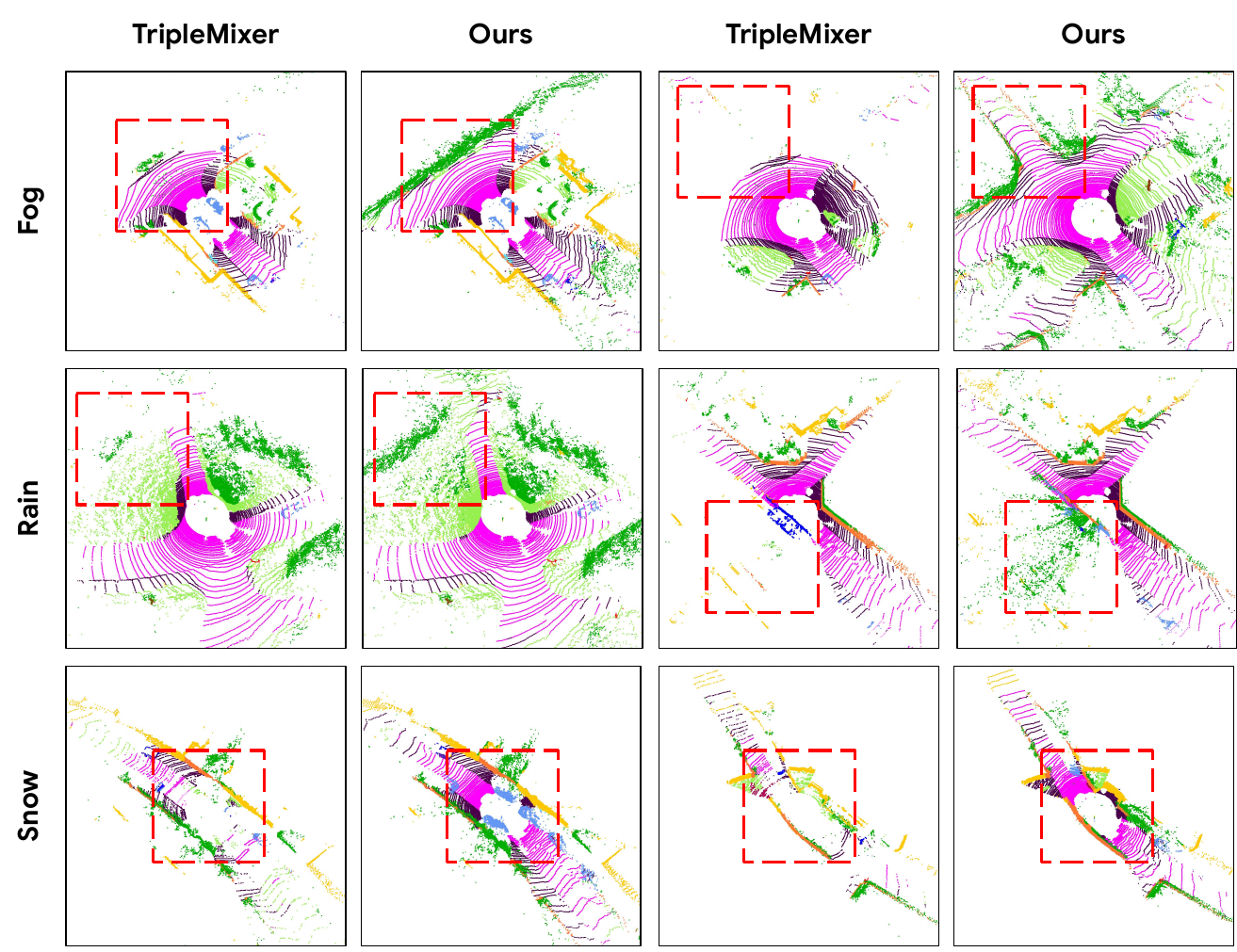}
  \caption{
  Semantic segmentation of restored scans using the same frozen clean-trained SpUNet.
  Compared with TripleMixer, our restoration recovers more complete geometric context and produces more coherent semantic predictions under fog, rain, and snow.
  Red boxes highlight representative regions.
  }
  \vspace{-0.4cm}
  \label{fig:qualitative_ss}
\end{figure}

Figure~\ref{fig:qualitative_ss} visualizes semantic predictions on restored scans.
The sparse geometry retained after discriminative filtering leaves surfaces and objects only partially supported, resulting in fragmented semantic regions.
Our restoration recovers more complete scene geometry and supplies the segmenter with stronger spatial context, producing denser and more coherent predictions across weather conditions.

\vspace{1ex}
\noindent\textbf{Perception on SemanticSTF.}
We next evaluate whether the same restoration models transfer from simulated degradation to real adverse-weather measurements.
Table~\ref{tab:ss_real} reports results on SemanticSTF, where all methods are applied directly without fine-tuning or test-time adaptation.
This setting introduces a substantial domain shift: the restoration models are trained only on simulated Adverse-KITTI corruptions, while the downstream segmenter is trained only on clean SemanticKITTI.

\rr{The raw SemanticSTF scans yield $11.29$ mIoU and $24.02$ mAcc, reflecting the severe mismatch between real adverse-weather measurements and the clean-domain segmenter.}
Discriminative filtering provides limited recovery, with 4DenoiseNet and TripleMixer reaching $13.30$ and $13.06$ mIoU, respectively.
Conditional R2DM improves substantially to $21.60$ mIoU, while conditional R2Flow further reaches $26.52$ mIoU and $35.82$ mAcc.
Our model achieves the best overall performance, reaching $27.94$ mIoU and $37.51$ mAcc, outperforming conditional R2Flow by $1.42$ and $1.69$ points, respectively. 
The improvement is consistent across all weather conditions and is largest under snow ($+2.13$ mIoU). Together with the paired Adverse-KITTI results, these zero-shot gains suggest that range-aware scheduling transfers beyond the simulated weather distributions used for training.

\subsection{Method Analysis}
\label{subsec:ablation}

\begin{figure}
    \centering
    \includegraphics[width=\linewidth]{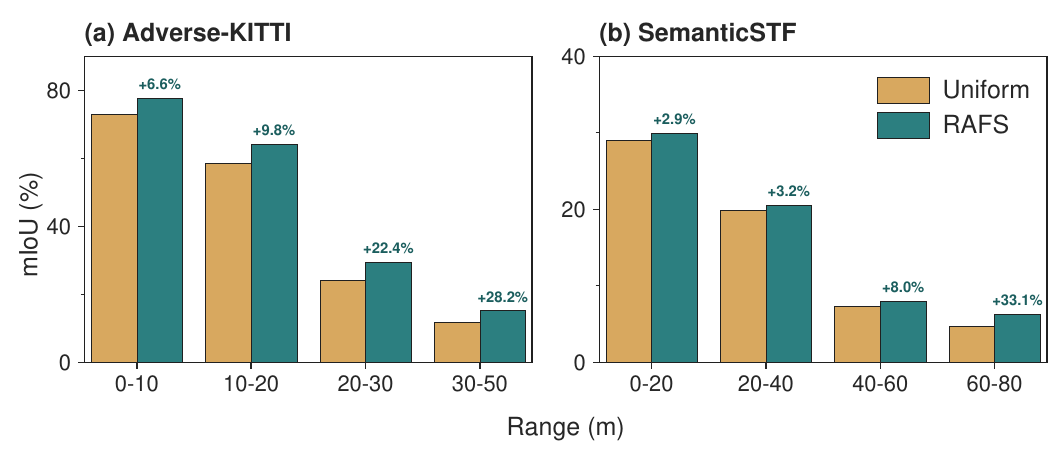}
    \vspace{-0.6cm}
    \caption{Semantic segmentation performance (\%) on Adverse-KITTI and SemanticSTF across different ranges. Numbers above the RAFS bars denote relative mIoU gains.}
    \vspace{-0.2cm}
    \label{fig:biniou}
\end{figure}

\noindent\textbf{Does RAFS benefit weakly observed regions?}
\rr{Figure~\ref{fig:biniou} reports range-binned mIoU using the same frozen segmenter.
RAFS improves all ranges on both datasets, with larger relative gains at longer distances.
On Adverse-KITTI, the gain increases from $6.6\%$ at $0$--$10$\,m to $28.2\%$ at $30$--$50$\,m; the most distant SemanticSTF bin gains $33.1\%$.
This consistent trend across simulated and real weather supports allocating greater flow progress to weakly observed geometry.}

\begin{table}[t]
  \centering
  \caption{\rr{Teacher ablations on scheduling strategies, stage effects and difficulty choices of RAFS on Adverse-KITTI ($256$ NFE).
  Best results are in bold.}}
  \label{tab:ablation}

  \begingroup
  \small
  \renewcommand{\arraystretch}{1.20}
  \setlength{\tabcolsep}{8pt}

  \sisetup{
    text-series-to-math = true,
    table-model-setup = \bfseries,
    table-number-alignment = center
  }

  \rr{\begin{tabular}{
      @{}l|
      S[table-format=2.2]
      S[table-format=2.2]
      S[table-format=2.2]
      S[table-format=2.2]@{}
    }
    \toprule
    Variant
    & {FRD $\downarrow$}
    & {FPD $\downarrow$}
    & {FSVD $\downarrow$}
    & {FPVD $\downarrow$} \\
    \midrule
    Uniform
    & 55.87 & 7.87 & 9.33 & 11.35 \\
    RAFS-Inv
    & 56.30 & 6.85 & 9.38 & 11.35 \\
    \textbf{RAFS}
    & 54.67 & 5.26 & \bfseries 4.59 & \bfseries 6.28 \\
    \midrule
    Training-only
    & 54.71 & 5.47 & 4.92 & 6.69 \\
    Sampling-only
    & 54.86 & 5.54 & 4.65 & 6.34 \\
    \midrule
    Range-only
    & 54.70 & 5.58 & 5.80 & 7.67 \\
    Validity-only
    & 55.05 & 6.41 & 7.16 & 9.11 \\
    Fixed-Invalid
    & 55.02 & 5.39 & 5.37 & 7.22 \\
    \midrule
    RAFS ($\gamma=0.1$)
    & \bfseries 54.21 & \bfseries 4.93 & 5.65 & 7.63 \\
    RAFS ($\gamma=0.5$)
    & 54.46 & 5.79 & 7.15 & 9.23 \\
    \bottomrule
  \end{tabular}}

  \endgroup
  \vspace{-0.4cm}
\end{table}

\noindent\textbf{Does scheduling direction matter?}
\rr{The first block of Table~\ref{tab:ablation} compares teacher schedules at $256$ NFE.
RAFS-Inv replaces $\alpha_i$ in Eq.~\eqref{eq:rafs_time_warp} with $\alpha_i^{-1}$, delaying high-difficulty regions.
RAFS reduces FPD, FSVD, and FPVD by $33.2\%$, $50.8\%$, and $44.7\%$ relative to uniform scheduling and improves all four metrics over RAFS-Inv.
These comparisons support advancing weakly observed regions toward the clean endpoint.}

\noindent\textbf{Decoupling RAFS training and sampling effects.}
\rr{The second block applies RAFS only during training or only during sampling, with uniform scheduling at the other stage.
Training-only improves FPD from $7.87$ to $5.47$ and FSVD from $9.33$ to $4.92$, supporting the benefit of cleaner target-side intermediate states for velocity learning.
Sampling-only reduces FSVD to $4.65$ and FPVD to $6.34$, supporting local-step reallocation.
RAFS at both stages achieves $4.59$ FSVD and $6.28$ FPVD, combining stronger structural supervision with denser late-stage integration.}

\noindent\textbf{How do difficulty cues and strength affect recovery?}
\rr{The third block tests the difficulty map: Range-only sets $\rho_i=0$ at invalid pixels; Validity-only sets $\rho_i=0$ at valid pixels; Fixed-Invalid replaces $p_i^{\mathrm{miss}}$ with $1$.
Combining both cues improves all four metrics over either cue alone, while learned $p_i^{\mathrm{miss}}$ reduces FSVD and FPVD by $14.5\%$ and $13.0\%$ relative to fixed invalid-pixel difficulty.
The fourth block varies $\gamma$: all tested strengths $\gamma\in\{0.1,0.2,0.5\}$ improve the four reported metrics over uniform scheduling, while the default $\gamma=0.2$ achieves the lowest FSVD and FPVD.}

\subsection{Inference Efficiency}
\label{subsec:efficiency}

\begin{table}[t]
  \centering
  \caption{Inference efficiency. \rr{FLOPs denotes the computational cost of one network evaluation, whereas FPS measures the complete restoration. $\dagger$ denotes compiler-level acceleration.}}
  \label{tab:latency}
  \begingroup
  \renewcommand{\arraystretch}{1.15}
  \setlength{\tabcolsep}{7.5pt}

  \sisetup{
    number-mode = text,
    reset-text-family = false,
    reset-text-series = false,
    reset-text-shape = false,
    table-number-alignment = center,
    text-series-to-math = true,
    table-model-setup = \bfseries
  }

  \begin{tabular}{
      @{}
      l|
      S[table-format=3.0]
      S[table-format=3.2]
      S[table-format=3.2]
      S[table-format=3.2]
      @{}
    }
    \toprule
    Method
    & \multicolumn{1}{c}{NFE}
    & \multicolumn{1}{c}{FLOPs\ (G)}
    & \multicolumn{1}{c}{FPS}
    & \multicolumn{1}{c}{FRD $\downarrow$} \\
    \hline

    4DN~\cite{4DenoiseNet}
    & 1
    & 39.87
    & 297.62
    & 280.55 \\

    TM~\cite{TripleMixer}
    & 1
    & 70.98
    & 22.44
    & 279.05 \\

    R2DM~\cite{nakashima2024lidar}
    & 256
    & 229.12
    & 0.25
    & 159.42 \\

    R2Flow~\cite{nakashima2025fast}
    & 2
    & 154.60
    & 16.37
    & 61.01 \\

    \hline

    A2CFlow-Teacher
    & 256
    & 220.57
    & 0.20 
    &  54.67 \\

    \textbf{A2CFlow}
    & 2
    & 156.43
    & 16.68 
    & 56.67 \\
    
    \textbf{A2CFlow$^\dag$} 
    & 2
    & 156.43
    & 55.03 
    & 56.67 \\




    \bottomrule
  \end{tabular}
  \vspace{-0.2cm}
  \endgroup
\end{table}

\rr{Table~\ref{tab:latency} compares restoration fidelity and inference efficiency in terms of NFE, per-evaluation FLOPs and complete-trajectory FPS. A2CFlow-Teacher achieves the best restoration fidelity but requires 256 network evaluations and runs at only $0.20$ FPS. 
To improve deployment efficiency, we combine RAFS with the established ReFlow and timestep-distillation techniques in flow matching, compressing the teacher into the final two-step A2CFlow. This increases full-inference throughput to $16.68$ FPS, while preserving better restoration fidelity than the prior methods considered.
We additionally apply \texttt{torch.compile} as a deployment-oriented compiler optimization, further increasing throughput to $55.03$ FPS without measurable fidelity degradation.}

\section{Conclusions}
\label{sec:conclusions}
We presented A2CFlow, a single-LiDAR adverse-weather restoration framework based on conditional rectified flow, together with Range-Aware Flow Scheduling (RAFS) to adapt transport progress to spatially varying observation reliability.
RAFS improves restoration fidelity without increasing network evaluations, and its gains persist after ReFlow and timestep distillation. 
The final two-step A2CFlow achieves strong restoration and downstream perception performance, transfers to real adverse-weather SemanticSTF scans, and reaches $55$ FPS with PyTorch compilation, demonstrating a favorable balance between restoration quality and practical inference efficiency.

\IEEEtriggeratref{7}
\bibliographystyle{IEEEtran}
\bibliography{IEEEabrv,root}

\end{document}